\documentclass[letterpaper, 10 pt, conference]{ieeeconf}  % Comment this line out if you need a4paper

\IEEEoverridecommandlockouts                              % This command is only needed if 
\makeatletter
\let\NAT@parse\undefined
\makeatother
\usepackage{graphics} % for pdf, bitmapped graphics files
\usepackage{epsfig} % for postscript graphics files
\usepackage{amsmath} % assumes amsmath package installed
\usepackage{amssymb}  % assumes amsmath package installed
\usepackage{hyperref}

\title{\LARGE \bf
Reinforcement Learning for Diverse Motion Tracking in Musculoskeletal Simulation with Biased Sampling
}

\author{Kelvin Toonen, Jiaen Wu, Zhaoming Xie and Shengling Shi% <-this % stops a space
\thanks{Kelvin Toonen and Shengling Shi are with the Delft Center for Systems and Control, Delft University of Technology, e-mail: \{k.a.b.toonen, shengling.shi\}@tudelft.nl.}%
\thanks{Jiaen Wu is with the School of Mechanical \& Aerospace Engineering,  Nanyang Technological University Singapore, e-mail: jiaen.wu@ntu.edu.sg.}%
\thanks{Zhaoming Xie is an independent researcher, e-mail: zxieaa@gmail.com.}%
}

\begin{document}

\maketitle
\thispagestyle{empty}
\pagestyle{empty}

\begin{abstract}%
Musculoskeletal simulation is an important tool 
% in identifying locomotion-related health concerns in patients. 
that gives insights into the kinematics, kinetics and most importantly joint loads for human motion. 
% Estimating joint loads is one of the most important pieces of information for diagnosing and treating patients with locomotion-related health problems.
% Therefore, it is crucial to make such tools as accurate as possible. 
Recent approaches have focused on training controllers using reinforcement learning to track a given reference trajectory under the guidance of a physics model. However, many methods struggle to track diverse motions with a single controller.
% and require a high amount of design complexity and extensive training to compensate for this. 
% One common way is to use a mixture-of-experts model, where several individual reinforcement learning tracking controllers have to be trained and combined with another . 
% We investigate the strength of a minimal controller with a single policy by using a curriculum-based approach from the character animation domain. The curriculum trains the controller more on difficult motion references when it starts to accurately track the easier trajectories. Instead of changing the architecture of the reinforcement learning algorithm, we change the training process in a way that applies to all algorithms. On top of that, we make use of a biomechanics-inspired exploration strategy to guide the controller towards finding muscle synergies. Through experimentation, we demonstrate that this approach increases the tracking performance on a dataset with different types of motion. 
% The focus of this work is instead on ... a minimal tracking controller 
To overcome this issue, other works utilize complex architectures and an abundant observation space, resulting in extensive training and a high amount of design complexity.
% We investigate the strength of a single tracking policy that uses a minimal observation space consisting of only the state variables and the reference trajectory. 
This work investigates whether a minimal approach can achieve tracking of diverse motions. We advance standard end-to-end training using a minimal observation space.
% Other works have focused on changing the architecture of the reinforcement learning algorithm, i
% In this work, we focus on changing the data distribution during training. 
Instead of changing the architecture of a reinforcement learning algorithm, our focus is on a curriculum-based approach inspired by the character animation domain. The curriculum trains the controller more on motion references that it failed to track successfully.
% difficult motion references when it starts to accurately track the easier trajectories. 
% On top of that, we make use of a biomechanics-inspired exploration strategy to guide the controller towards finding muscle synergies. 
Through numerical experimentation, we demonstrate that this approach increases the tracking performance on a dataset with different types of motion, from walking in a straight line to making abrupt turns. 

\end{abstract}

\begin{keywords}%
  Musculoskeletal simulation, reinforcement learning, tracking controller, diverse motions, curriculum learning
\end{keywords}

% \section{Introduction}

% \begin{itemize}
%   \item Limit the main text (not counting acknowledgments or references) to 10 PMLR-formatted pages, using this template.
%   \item Include {\em in the main text} enough details, including proof details, to convince the reviewers of the contribution, novelty and significance of the submissions.
%   \item Make sure to cite references for related literature and for any claims that are not established in the paper using the \texttt{\textbackslash citep} and \texttt{\textbackslash citet} commands, e.g. \cite{levine2016end}, \citet{doyle2003guaranteed}, \citet[Theorem 2.2.1]{vershynin2018high}. We have provided a sample \texttt{.bib} file.
% \end{itemize}

\section{Introduction}
% Investigating the inner workings of the human body has many possible applications in healthcare. 
Investigating the complex human body and how motion is achieved, remains an important topic in healthcare.
A prominent case is research into human locomotion, where details about the dynamics necessary for everyday movement are investigated.
% details about the dynamics of the body can help understand one of the most basic activities in everyday life. 
To avoid invasive procedures, studying human locomotion is often done through musculoskeletal simulation, which has led to advances in exoskeleton design~\cite{Barati_2026}, injury risk and disease analysis~\cite{Ji_2023, Sun_2023} and synthetic gait generation~\cite{Yamada_2025}. Musculoskeletal simulation works by finding the muscle activations of a musculoskeletal model to simulate motion. 
% This is usually done to study individuals, which means that we require the skeleton of the simulation to match the kinematics from a reference.
The resulting motion should match the kinematics of the reference motion from a human subject.
The classical way to do musculoskeletal simulation is to use static or dynamic optimization, such as the different inverse dynamics methods used in OpenSim, a software targeted towards biomechanical research~\cite{Delp_2007}.
Recent advancements in musculoskeletal simulation, however, have relied on reinforcement learning to create a controller that outputs the muscle activations~\cite{Park_2025, Simos_2026, Li_2026, Wei_2026}.
% needed to perform a given reference motion
The goal of these controllers is motion imitation, where the controller must learn to track a kinematics reference. While optimization-based methods have to perform all optimization calculations anew to analyze similar motions, reinforcement learning produces a controller that can be reapplied without retraining. However, designing a reinforcement learning controller to accurately track multiple motions is still an unsolved~problem.

Tracking multiple motions adds to the reusability of reinforcement learning controllers, as it can allow for generalization to unseen motions. 
% This would mean that the provided datasets do not need to be homogeneous to train an accurate controller. 
In robotics, this problem has been investigated thoroughly for humanoid robots with various approaches~\cite{Cheng_2024, Peng_2025, Liao_2026, Luo_2026}. However, compared to many robotics applications, the musculoskeletal domain is high-dimensional, highly overactuated, and highly correlated. Musculoskeletal models have more muscles than degrees of freedom and muscles are correlated through muscle synergies.
% virtually none of the robotics applications come close to the dimensionality found in musculoskeletal models. 
Recent works using reinforcement learning in the musculoskeletal domain have addressed the issue of diverse motion by using a mixture-of-experts architecture~\cite{Park_2025, Simos_2026, Park_2022}, where several controllers that are specialized in specific motions coordinate to track different motions. The main downsides of this approach are that it leads to design overhead, results in inaccurate transitions between motions and has difficulties with capturing compound movements~\cite{Xu_2025}. Other works that focus on training a single controller for different motions, require extensive training and use large observation spaces.
% There has also been work done using a single controller, where both past and future information is given in the observation~\cite{Li_2026}. However, they require a fine-tuning step for any motion other than one similar to walking.
% Their work and related works include, for example, motion phase, foot contact and end-effector positions, on top of the generalized coordinates, as part of the observation. However, it is not clear which parts of the observation are necessary to get a reinforcement learning controller for a musculoskeletal model, as most works do not go into detail on design decisions on the level of reward design, observation space or hyperparamer. 

In this work, we develop a reinforcement learning-based controller for musculoskeletal simulation using a minimal design. We use standard PPO for motion imitation with a single policy and an observation vector based only on state variables and reference feedback. Additionally, we incorporate an exploration strategy for reinforcement learning that uses the correlations between muscles to effectively explore the action space~\cite{Chiappa_2023}.
Lastly, we adopt a curriculum approach that was successfully applied in the character animation domain to track diverse motions~\cite{Luo_2023}. This work investigates the effect of this curriculum on training a minimal musculoskeletal controller to track a set of diverse motions.
% In this work, we investigate how we can address this machine learning problem from control theory and then look at which engineering methods we can use to further optimize the tracking performance of our reinforcement learning controller. 
% Our aim is to work towards a more methodological approach to design machine learning controllers for musculoskeletal simulation.
% For the exploration strategy, we use Lattice~\cite{Chiappa_2023} to exploit the muscle synergies found in this domain. Lattice guides the reinforcement learning exploration process towards finding correlations between muscles. 
% Furthermore, the effect of a curriculum on training such a minimal controller to track a set of diverse motions is investigated. To incorporate a curriculum, we adopt the trajectory sampling approach that was successfully applied in the character animation domain to track diverse motions~\cite{Luo_2023}. 
The method induces a curriculum by changing the trajectory sampling distribution during training. This method periodically evaluates the controller during training on all the reference trajectories to determine which ones are still difficult for the controller to track. Then the sampling probability of the harder motion trajectories is increased during training, creating a curriculum that forces the controller to learn to track multiple motions. Crucially, the sampling probability of the easier motions always remains non-zero, mitigating the problem of catastrophic forgetting. As this approach introduces a bias towards the more difficult motions, we refer to this approach as biased sampling. 
% We explain the mechanisms behind this approach and identify its limits in the context of human musculoskeletal simulation.
% As the name given for this approach by the original paper refers to the process of creating new 

% We do this by first describing what makes the musculoskeletal domain unique compared to robotics by identifying the difference in terms of the system dynamics.
In this paper, we first describe the musculoskeletal model of this work.
% try to address the problem at a fundamental level: what information is needed for a reinforcement learning controller to control a musculoskeletal model? We try to find what makes the musculoskeletal domain unique compared to robotics and combine this with engineering tricks that help to learn complex tasks, so as to train a single controller. Starting from theoretical reasoning, we identify what information is strictly necessary to be able to solve the problem of imitating a reference motion using muscles. 
% From that, we try to find what can be added to the observation to help
Then, we investigate the reward design along with some hyperparameters that are relevant for tuning a reinforcement learning controller for musculoskeletal simulation.
Finally we illustrate how we can use the biased sampling to facilitate learning on a diverse set of data.
% and how we can inject noise into the action to explore muscle combinations as proposed by~\citet{Chiappa_2023}.
% We then also look at why some hyperparameters are crucial to tune and then reason about the values they should take, supported by experimental results. Finally, 
% We demonstrate that the resulting controller has good tracking performance on a dataset of different motions.
We demonstrate that the curriculum approach is beneficial for learning to track a diverse set of motions, such as walking, running and turning, by validating it against the more standard uniform sampling-based approach.

\section{Related Work}
% In this section I will discuss some works. I will split this up into a few parts. One part to talk about papers that use a VAE or diffusion, one part that tries to tackle the problem of multiple motions and maybe short part about static/dynamic optimization approaches.
\paragraph{Tracking diverse motions in character animation and robotics.} Character animation and robotics both share the desire to accurately model certain motions. In character animation DeepMimic uses an ensemble of controllers to achieve tracking of diverse motions~\cite{Peng_2018}. Luo et al.~\cite{Luo_2024} rely on the distillation of the knowledge of several experts into an encoder-decoder architecture. This introduces a latent space, where they train a controller to output actions in this latent space, which in turn are decoded into actions in the original space. Another approach uses a type of curriculum learning, where a new controller is created for more difficult motions~\cite{Luo_2023}. More specifically, the current controller is tested on a set of motions and all of the motions that it cannot track are used as the dataset for a new controller. However, after the publication, the authors found that this curriculum also works well for a single controller. In this case, the controller is evaluated regularly and each time is trained more on the motions it failed to~track.

In the robotics domain Peng et al.~\cite{Peng_2025} use a curriculum from walking to standing to running to train a controller that can do all three types of motion. Similar to the approach by Luo et al.~\cite{Luo_2024}, Liao et al.~\cite{Liao_2026} train an encoder-decoder network to create a latent space for their controller. They specifically use diffusion models, which learn the gradient fields of the motion distributions, which makes it easier for a single controller to learn to track multiple motions. More recently, works like from Luo et al.~\cite{Luo_2026} have started using powerful vision-language-action models for tracking motions. These models are based on large-language models, which are known for their diversity of learning different tasks.
% \cite{Luo_2020}

\paragraph{Tracking diverse motions in musculoskeletal simulation.} Currently, in the musculoskeletal control domain, tracking diverse motions is usually achieved through a mixture-of-experts type design~\cite{Park_2025, Simos_2026, Park_2022}. 
% Similar to this design type is an approach in which the network is conditioned on a subset of the motions~\cite{Chen_2025}. 
Such approaches introduce design complexity and increase the amount of training needed.
Recent works have tried to address the shortcomings of approaches using multiple experts. Chiappa et al.~\cite{Chiappa_2025} distill the knowledge of several experts into a single policy by using output actions of the experts as a ground truth for the single controller to replicate. However, given that this method was mainly used on arm-related tasks, the authors mention that this approach has difficulty capturing a task like walking due to the difference in complexity.
Other work learns a single controller from scratch by incorporating residual layers in the neural network to propagate key information~\cite{Li_2026}. 
% Their controller is able to finetune to many different motions using a single controller, including dynamic motions like jumping. This work also gives experimental insights into how to tune a select few important hyperparameters. 
Even though they illustrate that their approach can learn to track a wide variety of motions, they require a finetuning phase for the skills that are not walking or running.
Wei et al.~\cite{Wei_2026} instead implement an encoder that creates motion embeddings for the given motion. Then the embedding is fed to the policy, along with state information. The output from this policy is given to a flow network, which updates the action to incentivize exploration. 
% To achieve a single policy capable of tracking multiple motions, they require training of a world model. This world model is a neural network approximating the simulator
Despite the accuracy shown for a single policy after their publication~\cite{MS-Emulator_2026}, the paper itself does not discuss how their approach can be used to achieve such a policy.

% Therefore, the problem of tracking diverse motions with a reinforcement learning controller for musculoskeletal simulation is still an open problem. While most works focus on adjusting the controller architecture to facilitate learning, we focus on a more general approach that can be used in many architectures. We augment the learning process itself through a curriculum, which could in turn be used together with these different architectures.
% Although the strength of a single controller is shown using different reinforcement learning architectures, it is unclear how much tracking performance can be gained by changing the data distribution during training. 
While these works increase design and training costs by using complex architectures, our work investigates a simpler, minimal approach. In this work, the focus is on keeping the standard reinforcement learning architecture for motion imitation fixed and showing the effects of a curriculum on tracking performance for a diverse set of motions. 

\section{Preliminaries and Problem Formulation}
% In this section I will briefly discuss some of the relevant background, like how the dynamics work behind Mujoco, briefly describe how a VAE works and describe the problem as an RL objective.

\subsection{Musculoskeletal dynamics}\label{subsec:musculoskeletal_dynamics}

\begin{figure}
    \centering
    \vspace{2.5mm}
    \includegraphics[height=0.108\textwidth]{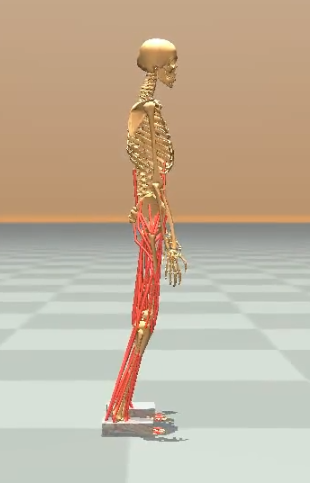}%
    \includegraphics[height=0.108\textwidth]{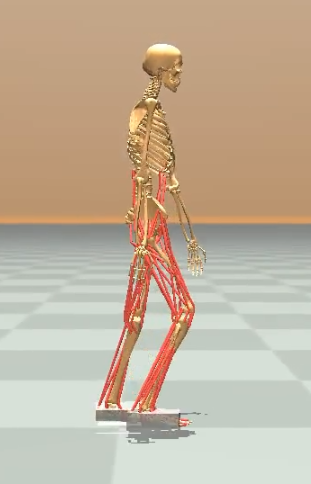}%
    \includegraphics[height=0.108\textwidth]{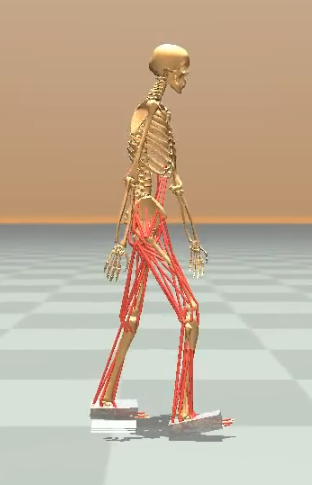}%
    \includegraphics[height=0.108\textwidth]{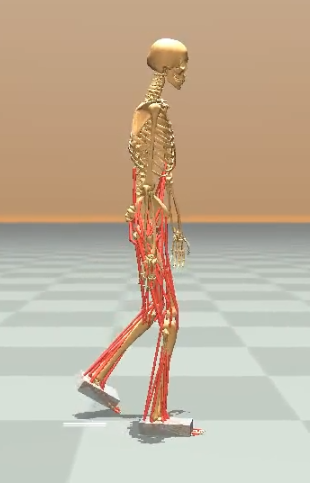}%
    \includegraphics[height=0.108\textwidth]{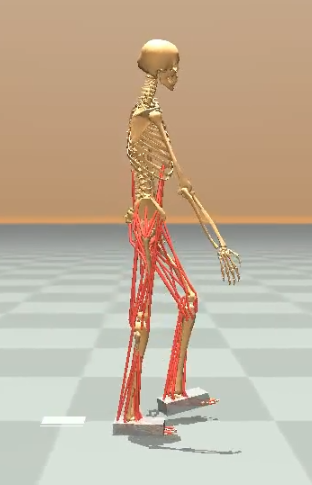}%
    \includegraphics[height=0.108\textwidth]{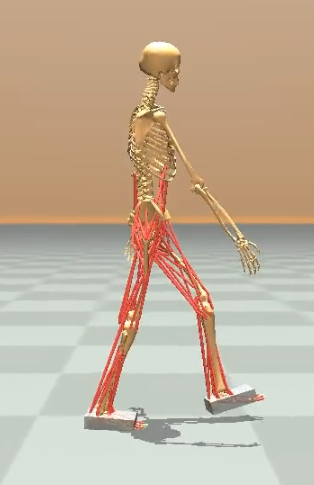}%
    \includegraphics[height=0.108\textwidth]{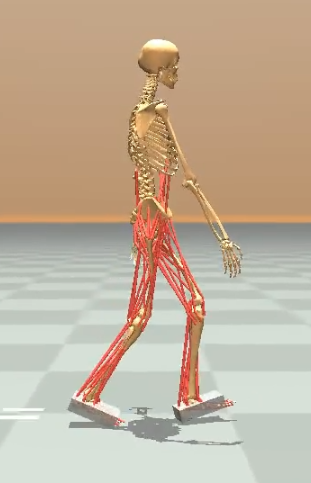}%
    \caption{Frames from a simulation of our curriculum-based controller tracking a walking reference.}
    \label{fig:sequence}
\end{figure}

In this research, we use a musculoskeletal model, which can be seen in Fig.~\ref{fig:sequence}, as implemented in LocoMuJoCo~\cite{Alhafez_2023}. It is based on the OpenSim model from Hamner et al.~\cite{Hamner_2010}. It has 92 muscles in the lower body, a torque-actuated upper body with 14 actuators and a total of 27 joints. Furthermore, although LocoMuJoCo allows for scaling the model, the standard model is 1.83m tall and weighs 65.9kg.

In MuJoCo the dynamics of this model are defined with the state variables $q$, $\dot{q}$ and $a$ as:
\begin{equation}
\begin{split}
    \dot{q} &= v,\\
    \ddot{q} &= M^{-1}(q) [-J_m^\top(q) F_M(q, v, a) \\
    &- c(q,v) + J_c^\top(q)f_c + \tau_p + \tau_\text{ext}],\\
    \dot{a} &= \frac{u_m - a}{\tau(u_m, a)}.
\end{split}
\end{equation}
Here, the generalized coordinates vector $q \in \mathbb{R}^{34}$ and its derivative $\dot{q} \in \mathbb{R}^{33}$ represent the position and velocity of the joints, including the pelvis. A quaternion representation is used for the pelvis orientation, but the respective angular velocities are described in three dimensions, resulting in a difference of one in dimensions between $q$ and $\dot{q}$.
% This connects back to the dynamics equation for the joint velocities $\dot{q}$, where the muscle activation appears inside the muscle force $F_M$. This means that in our system, the muscle activation influences the joint velocities and in turn the joint positions.  
The muscle force $F_M$ is mapped to generalized forces by the Jacobian $J_m$. Similarly for the Jacobian $J_c$ which maps the constraint forces $f_c$, such as the force preventing the overextension of joints, to generalized forces. In this system, we also have the combination of Coriolis and gravitational forces $c(q, \dot{q})$, the passive generalized force $\tau_p$ and the external generalized force $\tau_{\text{ext}}$. These are common in most systems found in robotics, along with the mass matrix $M(q)$. 

In the musculoskeletal setting, the muscle activation $a \in \mathbb{R}^{92}$ are the final state variable.
% , which represents the electrical state of the muscle~\cite{Seth_2011}.
The dynamics of the muscle activations depend on the muscle excitations $u_m \in \mathbb{R}^{92}$, which are supplied by the controller.
% the neural signals from the central nervous system. In our case, the controller supplies these excitations. 
Furthermore, it is important to note that due to the upper-body being actuated by 14 torque motors, the total action vector is $u \in \mathbb{R}^{106}$ in our system. 
% The muscle activations $a$ approach the desired excitation $u_m$, but muscle activations are not as instantaneous as these excitations. Muscle activations are based on chemical reactions, which will slowly approach the desired excitation. 
To model the activation dynamics, the effective time constant $\tau(u,a)$ is used, which is defined~as:
\begin{equation}\label{eq:tau}
    \tau(u_m, a) = 
    \begin{cases}
        \tau_\text{act} (0.5 + 1.5 a) & u_m - a > 0 \\
        \tau_\text{deact} / (0.5 + 1.5 a) & u_m - a \leq 0.
    \end{cases}
\end{equation}
% a filter that makes the activation $a$ slowly approach the desired $u$. 
$\tau_\text{act} = 0.01$ and $\tau_\text{deact} = 0.04$ are the activation and deactivation time constants, respectively. 
% Muscle activation impacts the muscle force $F_M$, but joint positions and velocities do as well in MuJoCo. In biomechanics, 
Muscle force $F_M$ depends on muscle activation $a$, muscle length $L_M$ and muscle velocity $\dot{L}_M$. However, MuJoCo makes the assumption that tendon length $L_T$ is fixed, which results in $L_M$ and $\dot{L}_M$ being determined solely by $q$ and $\dot{q}$.
% where the tendon and the muscle together constitute the actuator. As the total actuator length $l(q)$ is the sum of the muscle and tendon length, $l(q)$ is directly determined by the muscle length $L_M$ and vice versa. Since the actuator length is determined by the position of the two joints it is attached to at each end, the muscle length can similarly be fully determined from the joint positions in MuJoCo. Since the muscle length $L_M$ is defined by the joint positions $q$ and consequently the muscle length velocity $\dot{L}_M$ is defined by the joint velocity $\dot{q}$, the muscle force can be fully described with $q$, $\dot{q}$ and $a$. 
Therefore, a static tendon is one of the most impactful assumptions that MuJoCo makes, which also influences our~results.

% Finally, $F_M$ is the muscle force, which does not depend on the muscle length, as in MuJoCo, the muscle length dynamics are fully defined by $q$ and $\dot{q}$. More specifically:
% \begin{align}
%     l(q) = L_T + L_M,
% \end{align}
% where the tendon length $L_T$ is static, meaning that the total actuator length $l(q)$ and muscle length $L_M$ are directly linked. Since total actuator length is defined as a shortest-path over the skeleton geometries, the total actuator length and muscle length are fully defined by $q$. Because of that, the muscle length velocity can be found through $\dot{q}$, meaning that neither muscle length nor its velocity are independent state variables. This is a contrast to actual muscle dynamics, where $L_M$ is a state variable due to the elastic tendon. Therefore, a static tendon is one of the most impactful assumptions that MuJoCo makes, which also influences our results.

The model we use also has so-called "box feet", which means that the feet are replaced with boxes that cannot be bent, while normal feet would be able to bend slightly. This simplification 
% is required by LocoMuJoco to use their pipeline using MJX, a JAX-powered version of MuJoCo. The 
results in a single contact geometry on each foot, which significantly speeds up computation during training using MJX, a JAX-powered version of MuJoCo.

\subsection{Problem formulation}
Motion imitation for reinforcement learning can be defined as a partially observable Markov decision process $\langle S; O; U; p; r; \gamma \rangle$, with the state space $S$, the observation space $O$, the action space $U$, the transition function $p$, the reward function $r$ and the discount factor $\gamma$. In the context of this research, the transition function is represented by the musculoskeletal system. The observations $o_t \in O$ are measurable properties that describe the states $s_t \in S$. In Section~\ref{subsec:observation_space} we explain our choice for the observation space.
% , where, for our approach, the observations are the joint positions and velocities of both the model at the current timestep, as well as those of the reference at the current timestep, and the current muscle activations. 
Based on these observations, a deep reinforcement learning controller is used to perform actions $u_t \in U$ within this process using a Gaussian policy $\pi_\theta(u_t|o_t)$. In the context of our musculoskeletal model, these actions are either torques for the upper body or muscle activations for the lower body. 
The objective of the controller is then to maximize the expected return $\mathbb{E}_{\pi_\theta} (\sum^\infty_{t=0} \gamma^t r_t)$, where $\theta$ is the parameter vector of the control policy and $r_t$ is the reward gained at time step $t$.

\section{Controller Design}
% Insights from designing baseline
% To accurately evaluate our architecture, we use a baseline based on standard reinforcement learning. To this end, we design a reinforcement learning controller to perform motion imitation. 

\subsection{Observation space design}\label{subsec:observation_space}
Related works have an abundant observation space, such as the feet contact forces, the motion phase and muscle fiber length~\cite{Simos_2026, Li_2026, Wei_2026}. Even though this might help with training, we want to focus on the minimal observation needed to make the observation space simpler to learn for the controller.
From the state variables that we identified in Section~\ref{subsec:musculoskeletal_dynamics}, we choose the observation $o_t = (q_t, \dot{q}_t, \hat{q}_t - q_t, \dot{\hat{q}}_t - \dot{q}_t, a_{t}) \in \mathbb{R}^{222}$. We include all of the state variables, namely the joint positions $q_t$ and velocities $\dot{q}_t$ and the muscle activations $a_t$ of the model at the current timestep $t$. We exclude the $x$ and $y$ coordinates in $q_t$, to make the observation agnostic to its location in space. 
% As $q_t$, $\dot{q}_t$ and $a_t$ are all the state variables of our system, this is all the information the controller needs to control the system. 
To incorporate reference information, we also include the joint position $\hat{q}_t$ and velocities $\dot{\hat{q}}_t$ of the reference at the current timestep $t$. More specifically, we calculate the difference between the reference and the model $\hat{q}_t - q_t$ and $\dot{\hat{q}}_t - \dot{q}_t$ and include these as part of the observation. We observed that using the differences significantly increases the convergence speed and final return. The reference at the current timestep is used to keep a feedback control formulation, similar to Li et al.~\cite{Li_2026} and Wei et al.~\cite{Wei_2026}.
% This means that the obervation vector is defined as $o_t = (q_t, \dot{q}_t, \hat{q}_t - q_t, \dot{\hat{q}}_t - \dot{q}_t, a_{t-1})$.

\subsection{Reward design for motion imitation}\label{subsec:reward_design}
% Here I will go into depth about how we tuned our controller, including reward parameters and the most important hyperparameters, and go into some detail as to why we have chosen these most important parameters. Also probably the place where I will talk about Lattice.
In motion imitation, the reward needs to reflect that the controller should stay close to the reference trajectory, while maintaining physical feasibility. 
To design our reward, we use the reward function from DeepMimic~\cite{Peng_2018} as a basis and add onto that regularization on the action size and rate. 
% To this end, a standard reward function is used~\cite{Li_2026}, where 
We define the reward at time $t$ as:
\begin{equation}
    r_{t} = w_{q} r^{q}_t + w_{v} r^{v}_t + w_{s} r^{s}_t + w_{\text{pelvis}} r^{\text{pelvis}}_t + w_{\text{size}} r^{\text{size}}_t + w_{\text{rate}} r^{\text{rate}}_t.
    \label{eq:reward}
\end{equation}
Here, $w_{q}$, $w_{v}$, $w_{s}$, $w_{\text{pelvis}}$, $w_{\text{size}}$ and $w_{\text{rate}}$ are the weights given to each respective reward component. The first terms, $r^{q}_t$ and $r^{v}_t$, are the joint position reward and joint velocity reward, respectively. More specifically, given current joint positions $q_t$ and joint velocities $\dot{q}_t$ at time $t$, they are defined as:
% \begin{equation}
%     r^q_t = \exp(k^q \cdot \sum_j \|q^j_t - \hat{q}^j_t\|^2),
% \end{equation}
% \begin{equation}
%     r^{v}_t = \exp(k^v \cdot \sum_j (\|\dot{q}^j_t - \dot{\hat{q}}^j_t\|^2)),
% \end{equation}
\begin{equation}
\begin{split}
    r^q_t = \exp(-k^q \sum_j \|q^j_t - \hat{q}^j_t\|^2), \\
    r^{v}_t = \exp(-k^v \sum_j (\|\dot{q}^j_t - \dot{\hat{q}}^j_t\|^2)),
\end{split}
\end{equation}
where $\hat{q}_t$ and $\dot{\hat{q}}_t$ are the reference generalized positions and velocities at time $t$, respectively, and $j$ indexes the joints with the exception of the pelvis. 
% These metrics are based on the angular positions and velocities. 
Similarly, $r^{s}_t$ is the tracking site reward, where we choose a number of important sites of the body such that these match the reference closely in 3D space: the pelvis, chest, shoulders, hands, hips, elbows, knees, and feet. In particular, it is defined as:
\begin{equation}
    r^{s}_t = \exp(-k^s \sum_s \|p^s_t - \hat{p}^s_t\|^2),
    \label{eq:site_reward}
\end{equation}
where $p^s$ is the site position, and $s$ indexes the sites.
Furthermore, we include a pelvis distance reward $r^{\text{pelvis}}_t$, which is based on the current position of the pelvis $p^{\text{pelvis}}$:
\begin{equation}
    r^{\text{pelvis}}_t = \exp(-k^{\text{pelvis}} \|p^{\text{pelvis}}_t - \hat{p}^{\text{pelvis}}_t\|^2).
\end{equation}
The pelvis distance reward helps the controller remain close to the reference in 3D space.
Finally, we penalize the size of the actions with $r^{\text{size}}_t$ and the change in action size of consecutive timesteps with $r^{\text{rate}}_t$:
% \begin{equation}
%     r^{\text{size}}_t = \|a_t\|^2,
% \end{equation}
% \begin{equation}
%     r^{\text{rate}}_t = \|a_t - a_{t-1}\|^2,
% \end{equation}
\begin{equation}
    r^{\text{size}}_t = -\|u_t\|^2, \quad
    r^{\text{rate}}_t = -\|u_t - u_{t-1}\|^2,
\end{equation}
where $u_t$ is the muscle excitation in the range $[0, 1]$ and torque control in the range $[-1, 1]$. These penalties approximate the effort minimization when performing motions and that the muscle activations should be smooth.

\subsection{Biomechanics-inspired exploration}
% Since our model has 92 muscles, the search space for the controller is large. However, muscles in the human body are correlated with one another. 
% For example, opposing muscles, such as the biceps and triceps, can partially cancel out the force that the other muscle is applying. This means that the effect on the position or velocity of a joint from action noise on one muscle can decrease, depending on the action noise of correlated muscles. Instead, we can make use of such correlations by applying correlated noise in the action space. 
Standard reinforcement learning adds Gaussian noise to the action $u_t$ to achieve exploration, which is irrespective of the correlations between muscles. In this work, Lattice~\cite{Chiappa_2023} is used, which injects correlated noise into the latent space. Lattice augments the exploration noise to depend on the weights of the final layer. As the final layer is directly connected to the action space, the weights represent the learned correlation between the different action components, i.e. the muscles. 
% This means that adding noise to the weights should translate to correlated noise between correlated muscles. 
In our experiments, we observed that Lattice speeds up training by making the controllers converge faster.

\subsection{Biased sampling}\label{subsec:curriculum-based_sampling}
For each episode during training, we randomly sample a trajectory and a starting timestep within that trajectory. An episode in reinforcement learning is a sequence of interactions between the controller and the environment. In our case, this means that the controller progresses through a single trajectory for multiple timesteps. 
% The sampling allows the controller to gain as much experience as possible for different reference trajectories and different sections of those references. 
Using a uniform distribution for sampling is standard practice in motion imitation through reinforcement learning. However, this is often not enough to train a controller that can track multiple motions found in the dataset, which has been the motivation for related works to use mixture-of-experts architectures.

Following Luo et al.~\cite{Luo_2023}, we instead evaluate the controller on every trajectory to assess which trajectories from the training dataset can be completed. We then increase the probability of sampling the failed trajectories as follows:
\begin{equation}
    p_{i,k} = \frac{n_{i,k}}{\sum_{j = 1}^{|\mathcal{D}|} n_{j,k}},
\end{equation}
where $n_{i,k}$ is the failure count of trajectory $i$ at evaluation $k \in \{0, 1,\dots, 100\}$ and $\mathcal{D}$ is the training dataset. $n_{i,k}$ represents the historical number of failures of trajectory $i$ after $k$ evaluations. To start with a uniform distribution with non-zero probabilities, we set $n_{i,0} = 1$ for all trajectories $i \in \{1, \dots,|\mathcal{D}|\}$. The evaluations are distributed evenly over the training timesteps; we evaluate every $\lfloor\frac{T}{N_e}\rfloor$ steps taken, where $\lfloor\dots\rfloor$ is the floor function. Here $T$ are the total training timesteps and $N_e$ is the number of~evaluations.

A failure is defined as the pelvis height leaving
% reaching an early termination condition before reaching the end of the trajectory. For this work, the early termination condition during evaluation is based on whether the height of the pelvis leaves 
a range relative to the pelvis height of the reference trajectory, which disincentivizes falling behavior. The height range is $[z_{\min} - 0.3, z_{\max} + 0.3]$ meters, where $z_{\min}$ and $z_{\max}$ are the minimum and maximum height of the pelvis in the reference trajectory. The early termination condition based on timesteps, as discussed in Section~\ref{subsec:hyperparameter_tuning}, is disabled during evaluation to allow for tracking the whole reference.

% Instead, we use the method proposed by~\cite{Luo_2023} to alter the sampling distribution. Specifically, we implement their soft-weighting approach, where we always include all trajectories in the current distribution. This is based on the evaluations done, which we do 100 times, evenly spaced throughout training. When we evaluate the controller, we select each trajectory once and each of them from the very first timestep. For each trajectory we keep track of how many times the controller has failed to complete this trajectory during the training process. During evaluation, the only early termination criterion we use is based on the vertical height of the pelvis. If the pelvis height leaves the range of $[0.8, 1.1]$ meters, we stop the episode, as this means that it is highly likely that the model is falling. If the model does not leave this range within the length of the reference trajectory, we consider that trajectory to be successfully completed. For all failed trajectories, we increase their failure count by one. Then, before we continue with training, we update the sampling distribution based on the failure counts.
% such that the probability for each trajectory is proportional to the number of failures during the evaluations so far. 
% More specifically, the probability of sampling a trajectory $i$ at evaluation step $t$ in a new episode is:
% To guarantee that each motion will be selected, we initialize the list of failures with ones.

The consequence of this approach is an induced curriculum. During the first evaluations, most, if not all, reference trajectories will fail. Then, the easiest references will be completed successfully during later evaluations and the focus slowly shifts towards the historically harder motions. If at any point the controller starts to forget how to complete a trajectory in favor of successfully completing other trajectories, the failure count will increase again, making that trajectory more likely during the next training phase.

\subsection{Hyperparameter tuning}\label{subsec:hyperparameter_tuning}
We use the implementation of a JAX-based PPO algorithm from LocoMuJoCo~\cite{Alhafez_2023} as a basis on which we build the curriculum and Lattice. PPO is widely used in the musculoskeletal simulation field and is built to achieve robustness and stability during training, which is important for these complex environments~\cite{Schulman_2017}. JAX allows us to accelerate training by, among other optimizations, parallelizing our computations and efficiently running them on the GPU~\cite{Jax_2018}.

% We performed tuning on the hyperparameters to find the ones that allow for accurate tracking of the reference trajectory. The best parameters can be found in Table~\ref{tab:tuning_parameters}. 
From initial experiments, we select the values for a list of hyperparameters, which can be found in Table~\ref{tab:tuning_parameters} in Appendix~\ref{app:hyperparameter}. 
% Firstly, we find that the episode horizon is important to keep short. 
The episode horizon is an early termination condition, which is used on top of the pelvis height condition, forcing the end of an episode after a number of timesteps. We find that it is important to keep it small enough to limit the variance in return between easy and hard trajectories. If the horizon is larger, the expected return can be increased by tracking the easier trajectories for longer, while neglecting the harder trajectories. Another important parameter is the number of update epochs, which determines the amount of gradient updates on collected data. We find similarly to Li et al.~\cite{Li_2026} that keeping this low not only increases the computational speed, but also the convergence speed. Tuning the batch size is another important step, as it needs to be large enough to give a good representation of the data when calculating the gradient. Given that we want to track multiple motions, the batch size should be able to contain as many of the different types as~possible.

% We found that two of the most important parameters for training our baseline were the discount factor $\gamma$ and the episode horizon. Since the discount factor is a variable that determines the foresightedness of the controller, it needed to be large enough to show the accumulation of rewards when staying upright at the start of training.
% % As we used early termination when the controller fell down, with a too low discount factor it was not aware that there was a major benefit to continuing the episode, as it could not "see" that from the starting position.
% On the other hand, the episode horizon is important for later on in the training, when the controller manages to remain upright. In reinforcement learning, an episode is one complete sequence of interactions with the environment before a terminal condition is reached. Since the episode horizon is a form of early termination, it needs to be large enough to ensure that the controller can keep tracking the reference. However, we found that it needed to be small enough to limit the variance in performance and limit the impact of episodes with favorable initialization, such that the controller does not rely on the specific initialization to get a good average performance.

\section{Results}

\begin{figure*}
    \vspace{2.5mm}
    \centering
    \includegraphics[width=0.32\linewidth]{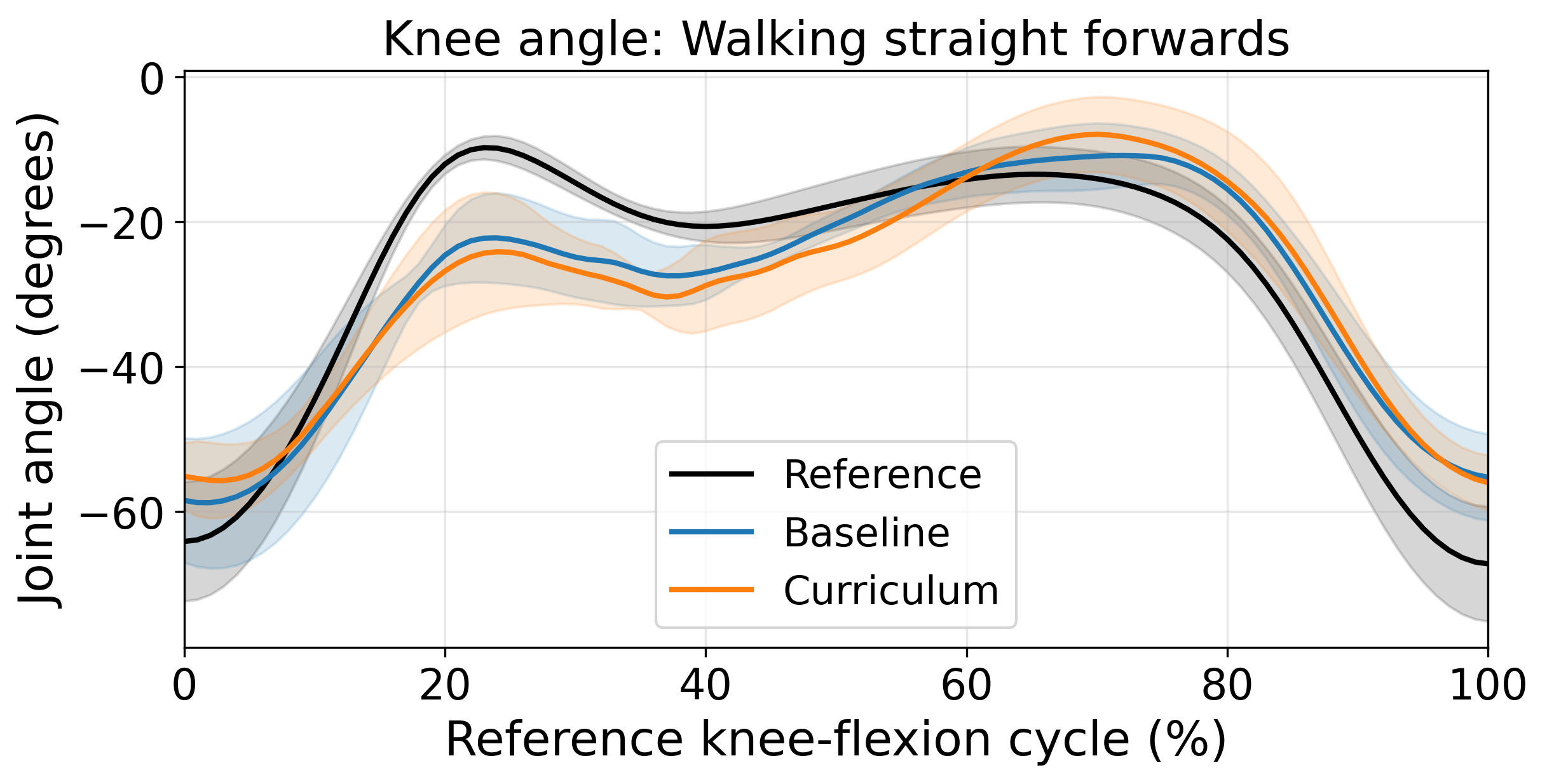}
    \includegraphics[width=0.32\linewidth]{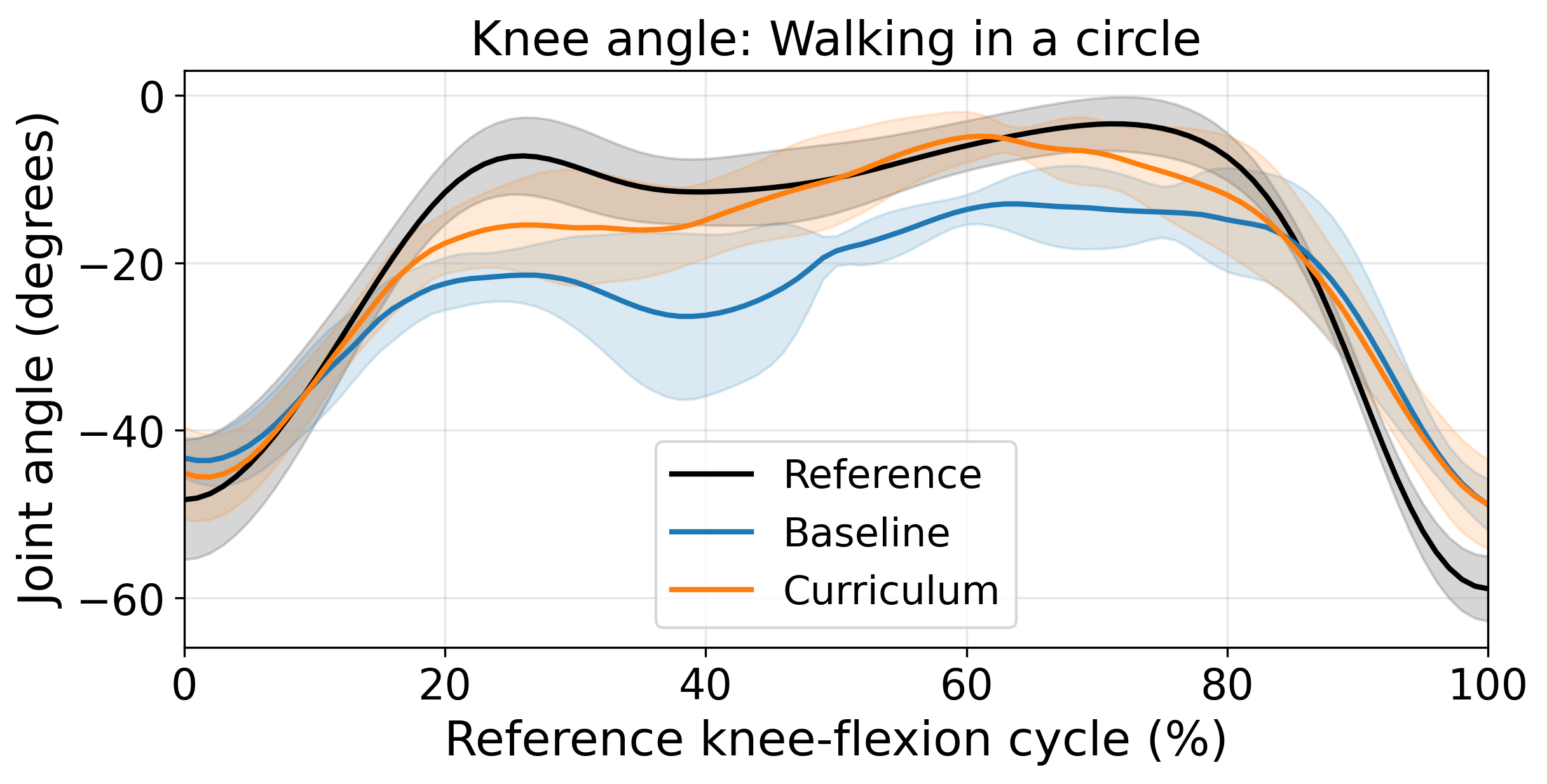}
    \includegraphics[width=0.32\linewidth]{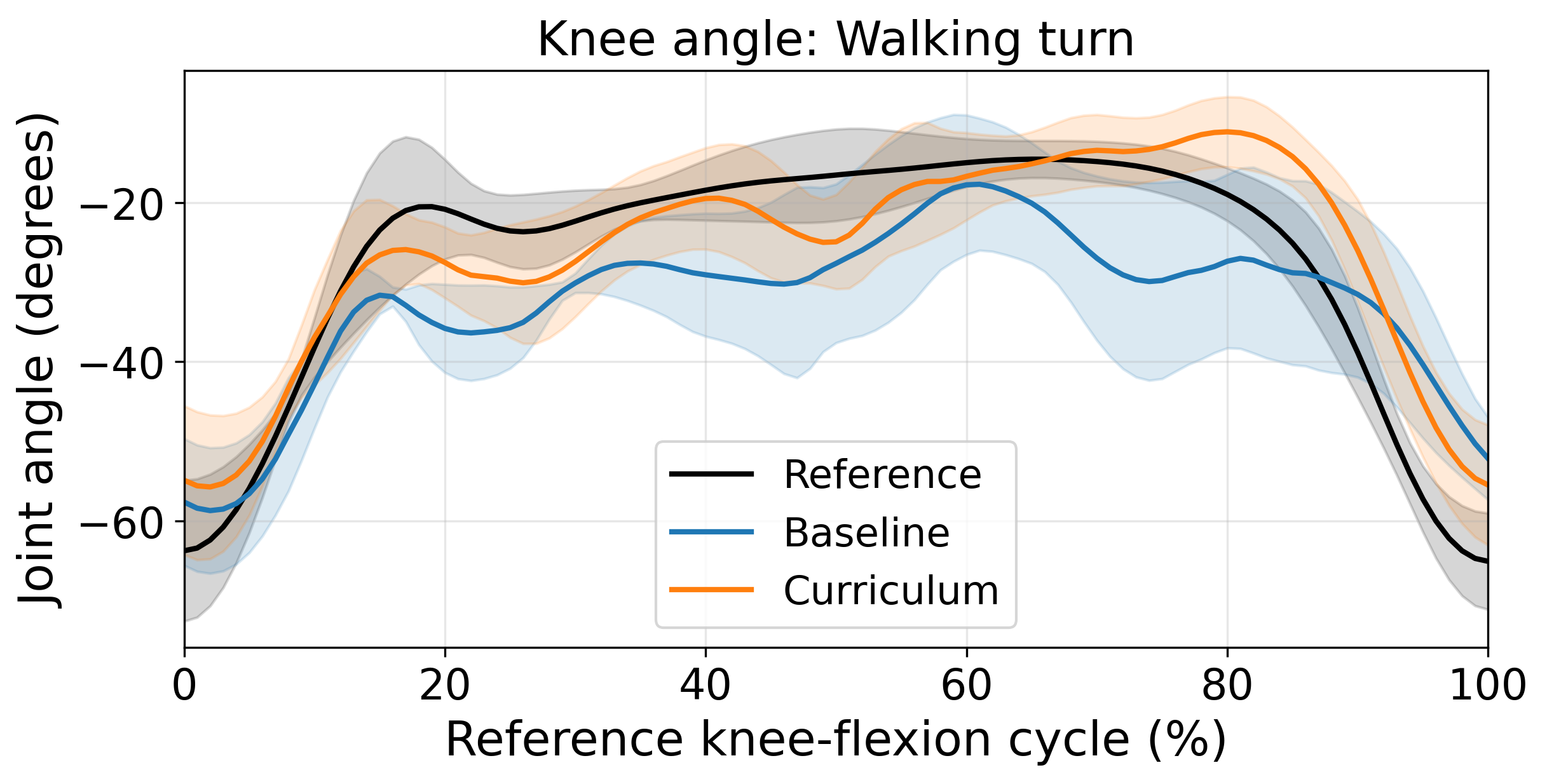}
    \includegraphics[width=0.32\linewidth]{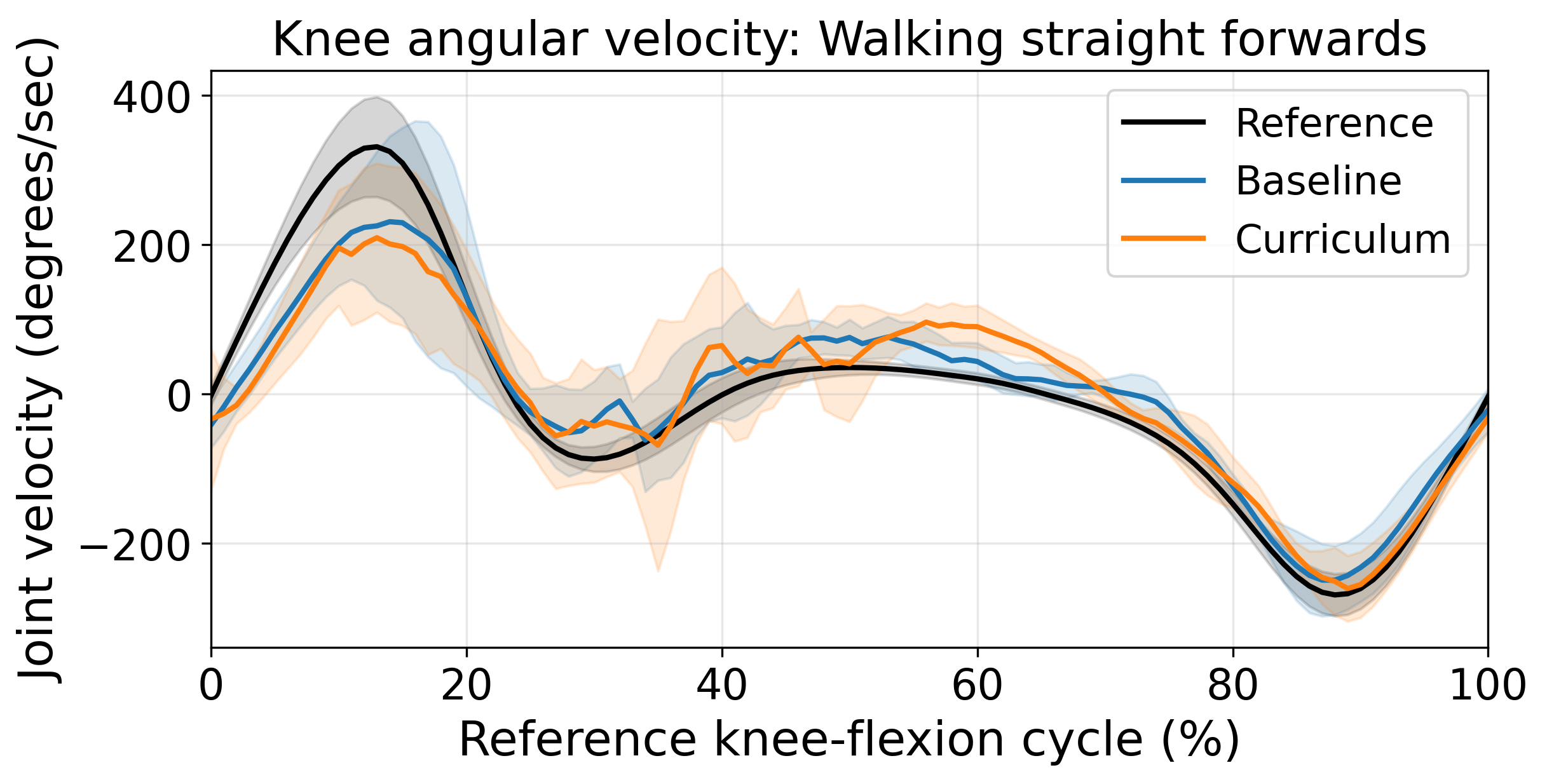}
    \includegraphics[width=0.32\linewidth]{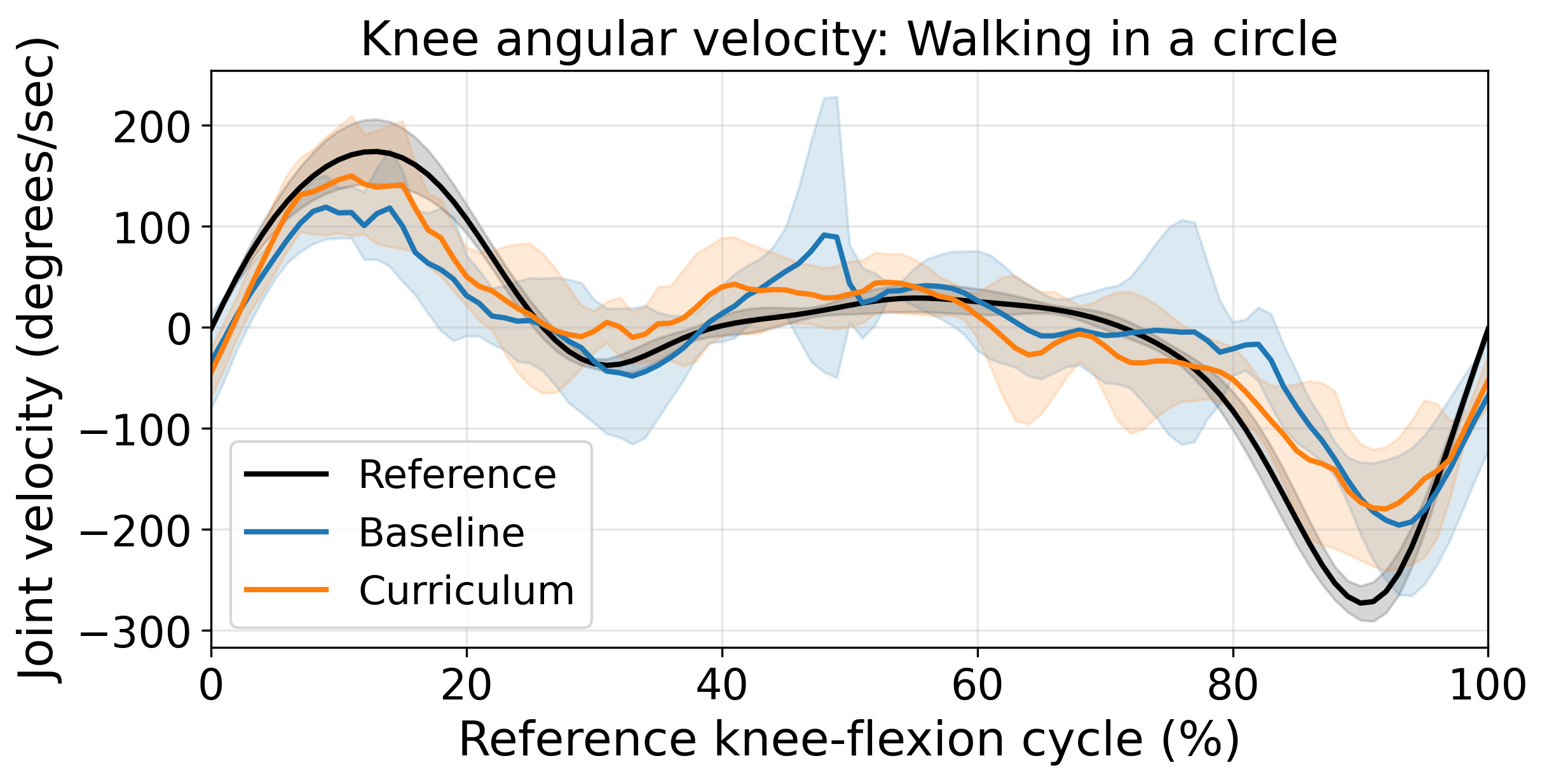}
    \includegraphics[width=0.32\linewidth]{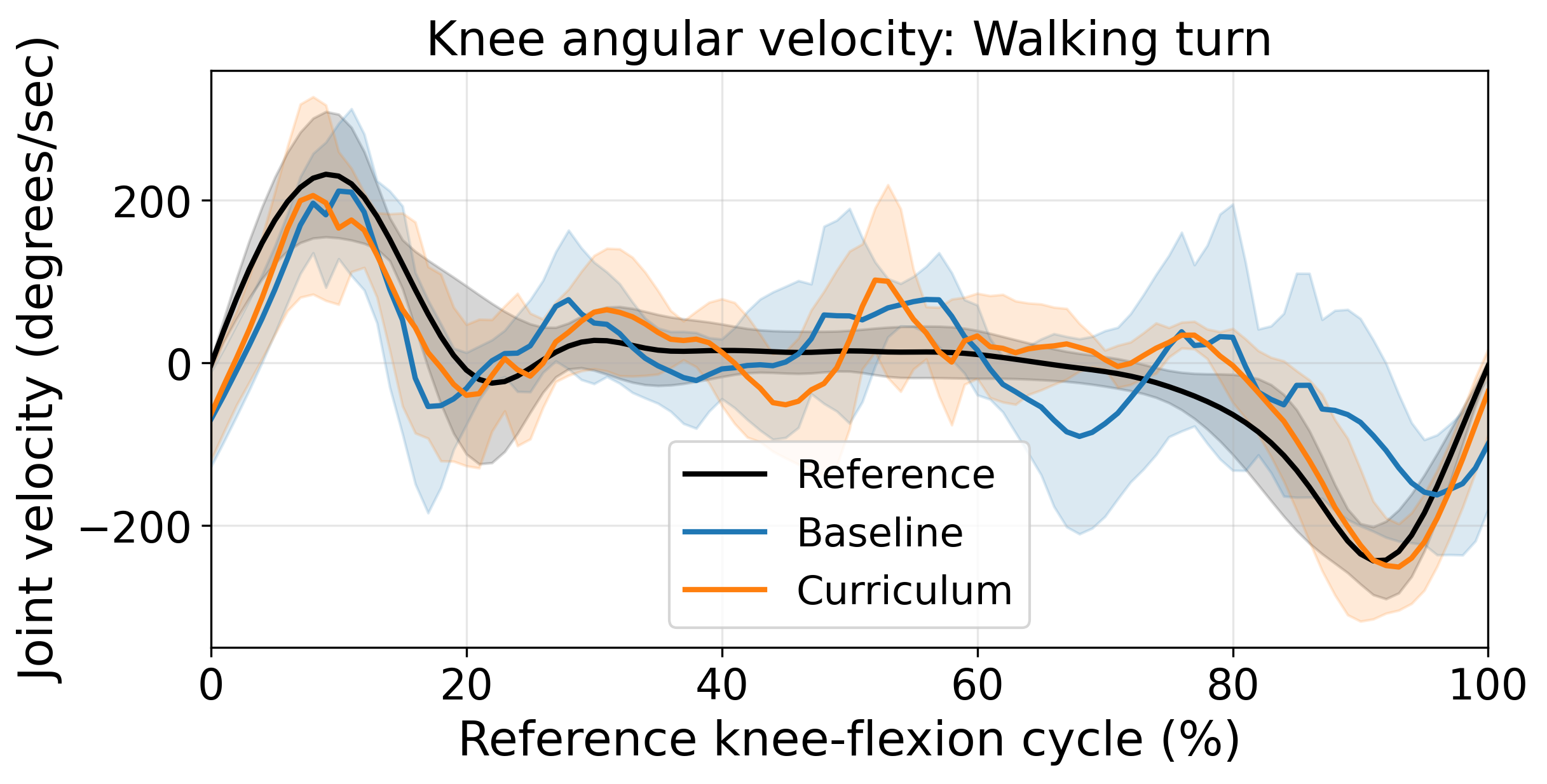}
    \caption{Knee angles and velocities of the curriculum controller and the baseline~controller. The results are shown for three walking motions that are averaged over three reference trajectories from the same subject each. Here, the turning represents sudden turns of $180^\circ$.}
    \label{fig:knee_kinematics_walking}
\end{figure*}

\begin{figure}
    \centering
    \includegraphics[height=0.11\textwidth]{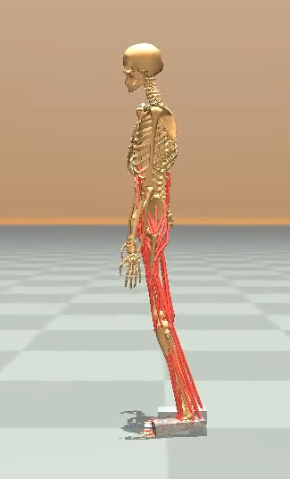}%
    \includegraphics[height=0.11\textwidth]{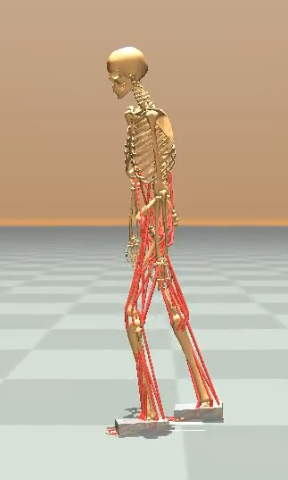}%
    \includegraphics[height=0.11\textwidth]{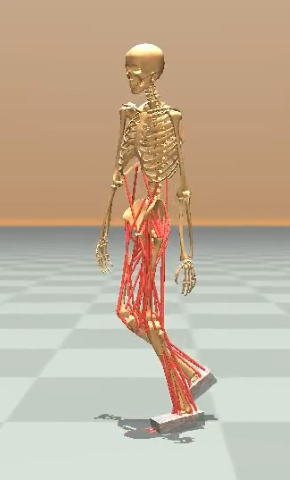}%
    \includegraphics[height=0.11\textwidth]{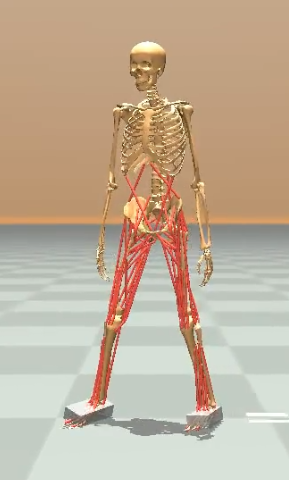}%
    \includegraphics[height=0.11\textwidth]{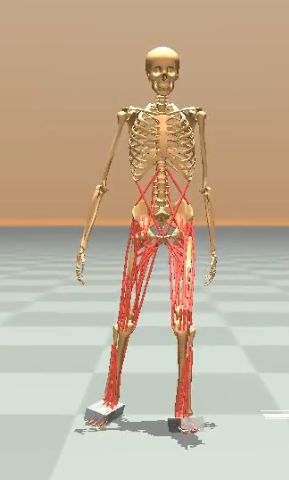}%
    \includegraphics[height=0.11\textwidth]{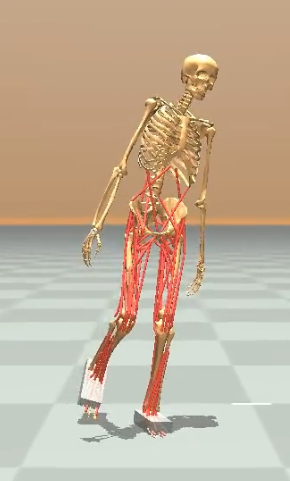}%
    \includegraphics[height=0.11\textwidth]{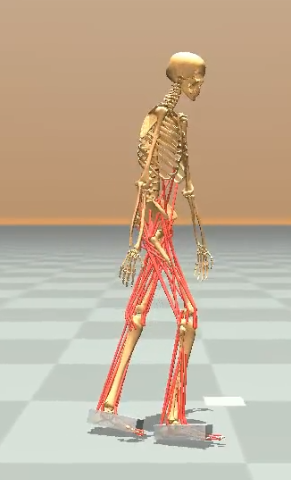}%
    
    \includegraphics[height=0.11\textwidth]{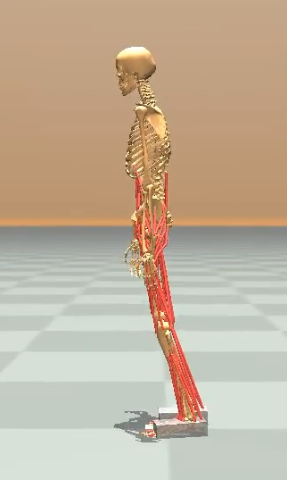}%
    \includegraphics[height=0.11\textwidth]{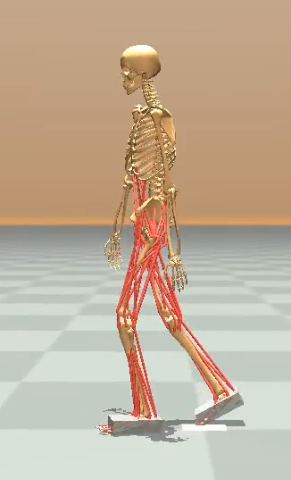}%
    \includegraphics[height=0.11\textwidth]{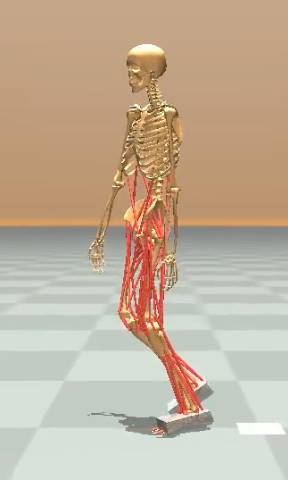}%
    \includegraphics[height=0.11\textwidth]{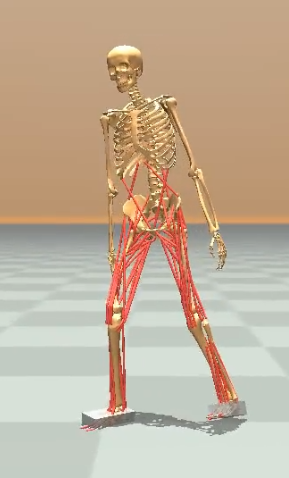}%
    \includegraphics[height=0.11\textwidth]{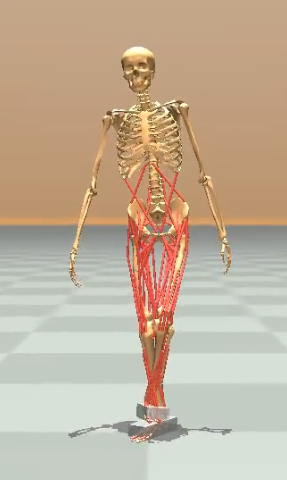}%
    \includegraphics[height=0.11\textwidth]{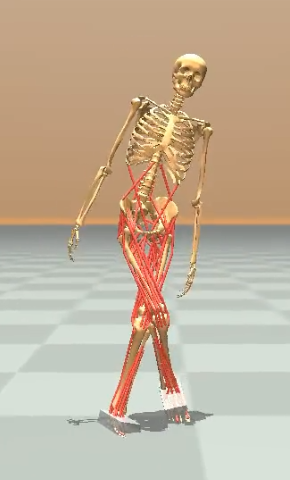}%
    \includegraphics[height=0.11\textwidth]{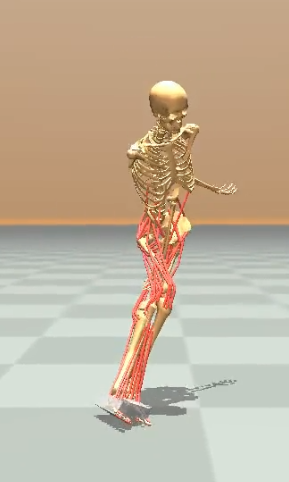}%
    \caption{Frames from a simulation of our curriculum (top) and baseline (bottom) controllers tracking a walking in a circle reference. Here, only the baseline fails to successfully complete the reference.}
    \label{fig:hard_sequence}
\end{figure}

% In this section I will summarize our most important results and validate it in as many ways as possible with biomechanical data.
\subsection{Experimental setup}
\subsubsection{Motion dataset}
% Here I will describe the dataset(s) we are using.
% These datasets are integrated such, that the model can be scaled to different sizes and the data will then be scaled appropriately.
We use a subset of the KIT dataset~\cite{Plappert_2016}, which is part of the AMASS database~\cite{Mahmood_2019}. We select 905 trajectories for the training dataset and a representative testing dataset of 104 trajectories. This choice is based on the datasets used in related works~\cite{Simos_2026, Li_2026, Wei_2026}. However, we remove some walking motions that require a handrail or a platform to stand on, as we focus on a flat terrain without any external forces. The testing dataset is only used at the end of training; evaluation during training is done with the training dataset. These datasets contain motions of walking at various speeds, walking backwards, taking sharp turns, walking in a circle and running. The testing dataset contains different instances of the same motions from the same subjects as the training dataset. As the AMASS database contains SMPL data, we retarget the reference motions4 to our musculoskeletal model. This is done using the retargeting from Li et al.~\cite{Li_2026} which we changed slightly to remove floating from the reference.

\subsubsection{Implementation details}
We trained our controller on the musculoskeletal model from LocoMuJoCo~\cite{Alhafez_2023}. Training our controllers costs roughly 30 hours per controller on a server with 4 NVIDIA GeForce RTX3090 GPUs when making use of parallel threads. For our reinforcement learning parameters, we use the ones described in Table~\ref{tab:tuning_parameters}. The controllers apply actions at a frequency of 100~Hz, while the physics are calculated at a frequency of 500~Hz. Therefore, the control action is repeated 5 times to the environment.

\subsubsection{Evaluation metrics}
Several metrics are used to assess the quality of our approach and a detailed explanation can be found in Appendix~\ref{app:hyperparameter}. Firstly, we use the mean episode return and success rate to assess the learning performance. The episode return is based on the reward function in Section~\ref{subsec:reward_design}. A higher return thus shows better performance of the controllers in terms of the considered objective. The success rate is defined in in Section~\ref{subsec:curriculum-based_sampling}, where it is the percentage of trajectories completed without falling. 
% A trajectory is completed successfully if the controller does not fall over during the trajectory. 
% Frame coverage gives context to the success rate, as it is defined as the percentage of completed timesteps in terms of the total timesteps of all trajectories in the dataset. This means that frame coverage is $100\%$ if the trajectory was completed successfully, otherwise it is the 
% Since most of the weight of the reward is in matching the reference, the mean episode return is an indication 
% Here, success rate is the percentage of episodes where the (musculo)skeletal system does not fall. 
% As we are focusing on improving the capabilities of the reinforcement learning controller, 
This metric helps judge the effectiveness of our architecture in terms of training the controller. 
% Moreover, these results are averaged over 256 parallel environments during training and XX during validation. Validation is performed periodically throughout training on the same data, but where the agent has a deterministic policy by predicting the mean. For our analysis in this work, we only consider the validation performed at the end of training.
Secondly, we use kinematics to assess the tracking performance of joint angles and velocities. 
% We use the kinematics of the reference and the kinematics of the controller that is trying to imitate that reference. 
% We include the standard deviation for the mean joint angles and velocities, where the standard deviation is taken over the means per joint. 
We use the root mean square error (RMSE) in our evaluation. 
% We use the RMSE to indicate the distribution of the errors by comparing it to the MAE. 
These results are taken after training, during which the controller uses a deterministic policy by taking the mean action.
% For the joint angle errors, we follow~\citet{McGinley2009} and consider an error of at most 5 degrees to be a good estimate. 
The kinematics of the controllers are evaluated over each reference trajectory.
Finally, we look at the joint resultant moment and muscle forces. As we do not have any ground truth for this data, we show them only to indicate how noisy our controller is in the actuator space. 
% We use the moments and muscle forces as an approximation to the joint loads, which are important for research in biomechanics~\cite{Seth_2018}.

\subsection{Curriculum Evaluation}

\begin{table}[]
\centering
\caption{Evaluation of curriculum and non-curriculum controllers.}
\begin{tabular}{lcccc}
Metric & \multicolumn{2}{c}{Baseline} & \multicolumn{2}{c}{Curriculum} \\ \cline{2-5}
 & Training & Test & Training & Test \\ \hline
Return $\uparrow$ & 97.99 & 97.61 & 98.55 & 98.09 \\
Success rate $\uparrow$ & 0.800 & 0.760 & 0.876 & 0.846 \\
Joint angle error (deg) $\downarrow$ & 10.08 & 10.09 & 9.64 & 9.67 \\
Joint velocity error (deg/s) $\downarrow$ & 48.79 & 48.80 & 48.73 & 49.30 \\
\end{tabular}
\label{tab:baseline_curriculum_metrics}
\end{table}

% \begin{table}[]
% \centering
% \caption{Evaluation of curriculum and non-curriculum controllers.}
% \begin{tabular}{lcccc}
% Metric & \multicolumn{2}{c}{Baseline} & \multicolumn{2}{c}{Curriculum} \\ \cline{2-5}
%  & Training & Test & Training & Test \\ \hline
% Return $\uparrow$ &  &  & 98.04 & 97.99 \\
% Success rate $\uparrow$ &  &  & 0.801 & 0.792 \\
% Joint angle error (deg) $\downarrow$ &  &  & 9.68 & 9.64 \\
% Joint velocity error (deg/s) $\downarrow$ &  &  & 50.06 & 49.92 \\
% \end{tabular}
% \label{tab:baseline_curriculum_metrics}
% \end{table}

To illustrate the effectiveness of our curriculum-based controller, we will compare it with a baseline controller. This baseline has all the same hyperparameters and includes Lattice, but it uses only a uniform sampling distribution during training. 

A summary of the results at the end of training can be found in  Table~\ref{tab:baseline_curriculum_metrics}. 
% Here we can see that the curriculum has had a positive impact on the tracking performance. 
For both training and testing, the average return and success rate of the curriculum are larger. For the trajectories that each approach fails to track successfully, we find that both mostly fail on turning. Although the datasets contain slow progressive turns, these failure cases are often very sudden turns of $180^\circ$. However, the curriculum controller has fewer such failures and one case where the baseline fails, while the curriculum succeeds can be found in Fig.~\ref{fig:hard_sequence}. The joint angle error is on average slightly lower for the curriculum than for the baseline, although the joint velocity errors are approximately~equal.
% This indicates that there is little difference between the two methods in terms of training performance. The difference in returns is 10, while the standard deviation exceeds 65, and similarly for the episode length. Given that the differences are much smaller than the underlying variability, we cannot conclude that there are any significant differences. The training metrics, which can be found in the Appendix, show similar differences. However, the mean training values favor the CVAE controller, which indicates that the baseline is more consistent between training and validation. Nevertheless, neither can consistently reach an episode length of 300, revealing that it is very difficult for both controllers to learn all of these motions at the same time. This illustrates the difficulty of learning multiple motions with one policy, despite walking and running being closely related motions, and similarly for squatting and jumping.

The knee angles and velocities during three different motions are illustrated in Fig.~\ref{fig:knee_kinematics_walking}. For both the curriculum and baseline, the knee velocities are noisy, but stay relatively close to the reference. In terms of knee angle, both controllers deviate approximately equally on the straightforward walking motion with the baseline being slightly closer. However, for the other two more difficult motions, the curriculum is much closer to the reference.
% We can see a similar trend when looking at the knee angles during walking in a circle in Fig.~\ref{fig:} in the appendix. Walking in a circle was the most difficult motion when inspecting the mean angle errors for both the baseline and curriculum controller. 
% This is also one of the motions in which the curriculum improves the most in terms of joint angle accuracy, compared to the baseline. 
% It can be seen that both are inclined to bend the right knee when standing still before walking. Inspecting the simulation reveals that both start to lean forward slightly.
% The curriculum controller can successfully track the reference with a joint angle RMSE of 8.33 degrees, while the baseline has an error of 7.90~degrees. 
% It should be noted that neither model knows which motion it is going to perform. Since they are also not given any information on the future, the static position at the start of both the squatting and jumping motions forces the controllers to be ready at any given moment.

\begin{figure}[]
    \vspace{2.5mm}
    \centering
    \includegraphics[width=0.75\linewidth]{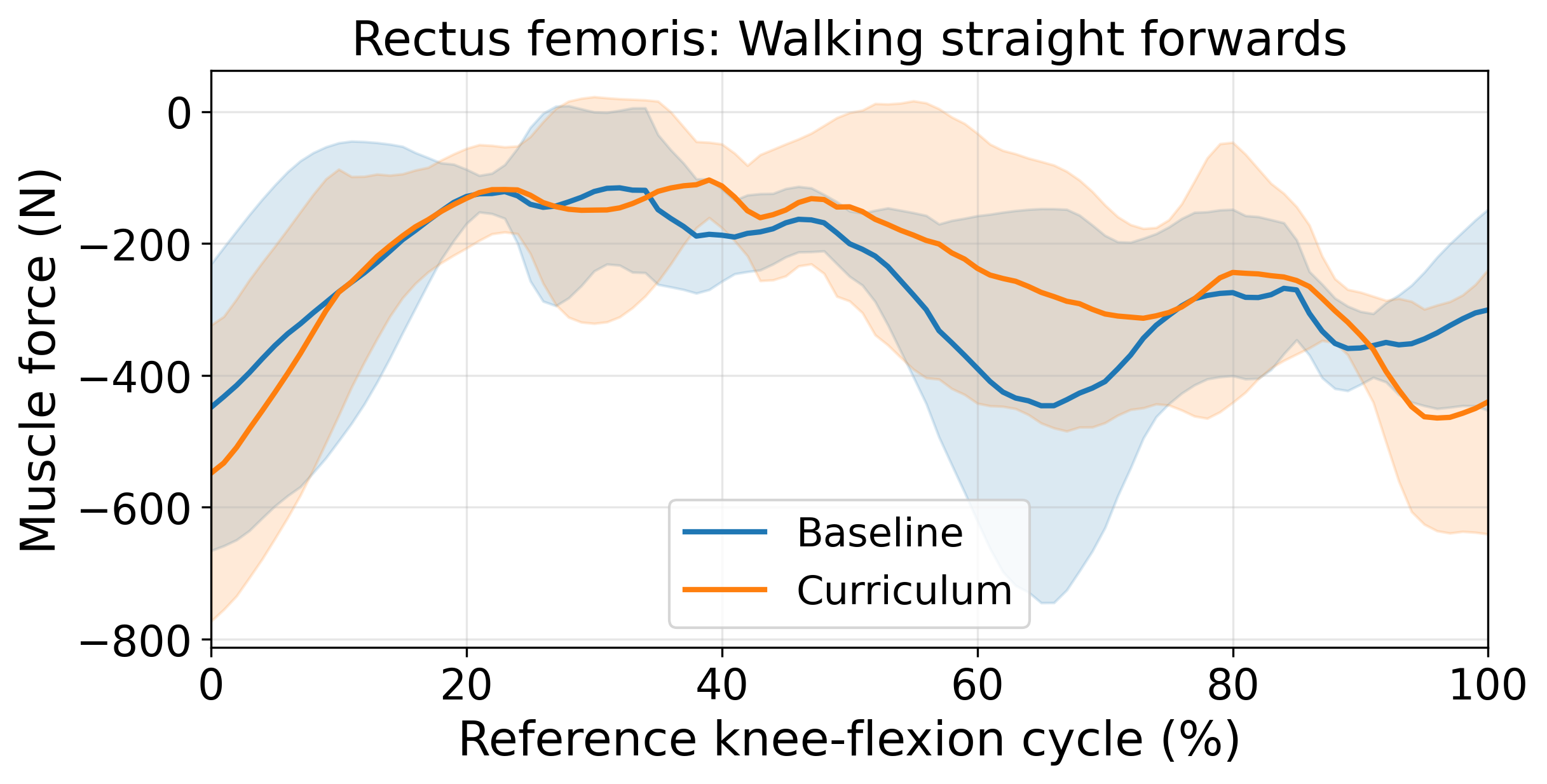}
    \includegraphics[width=0.75\linewidth]{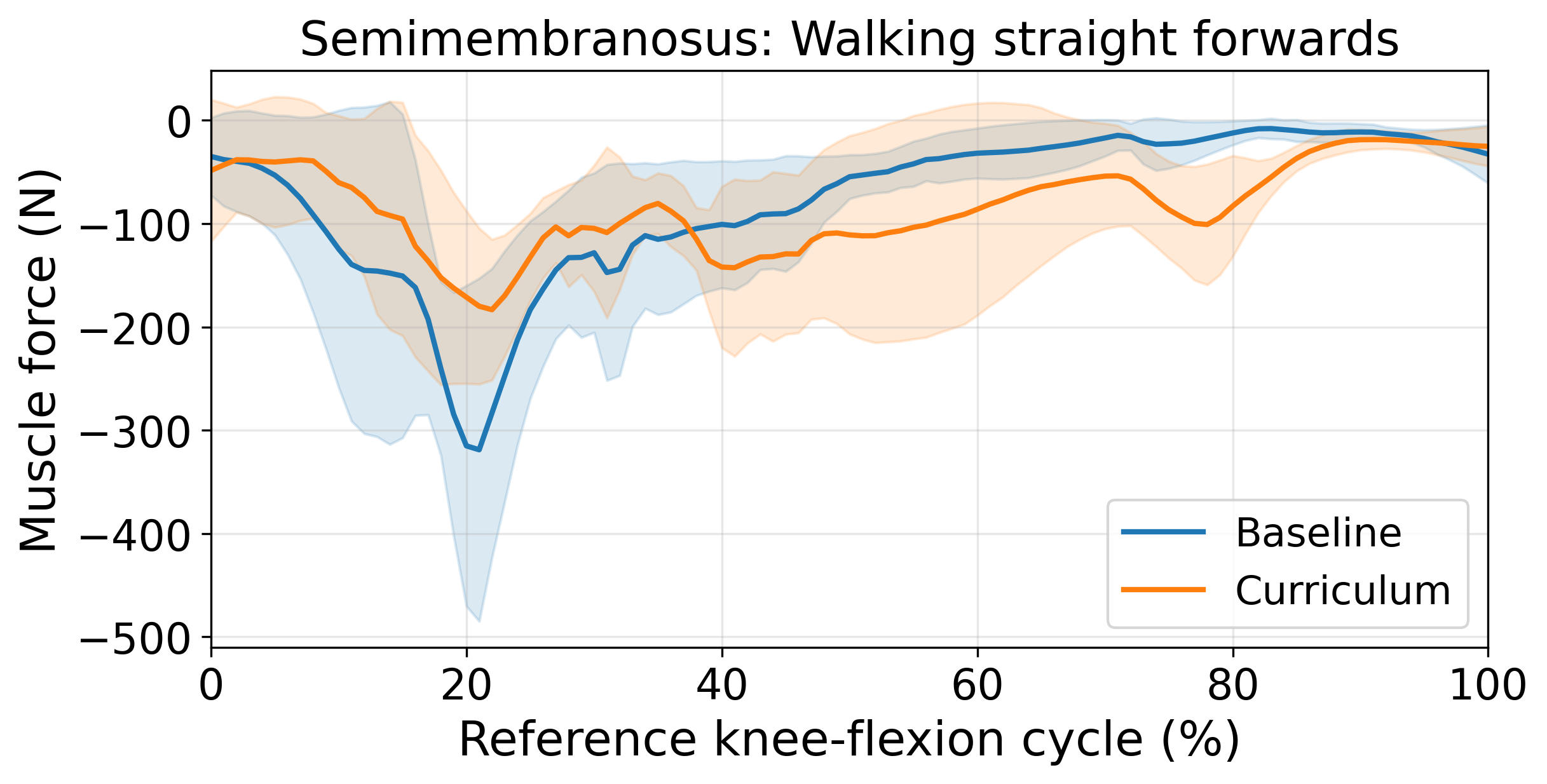}
    \caption{Muscle forces of the rectus femoris and semimembranosus of the curriculum controller and the baseline~controller during the walking straight forwards motion. The results are averaged over three reference trajectories from the same subject. The convention in MuJoCo is to represent the pulling of the muscles by a negative force.}
    \label{fig:knee_muscle_forces_walking}
\end{figure}

\begin{figure}[]
    \centering
    \includegraphics[width=0.75\linewidth]{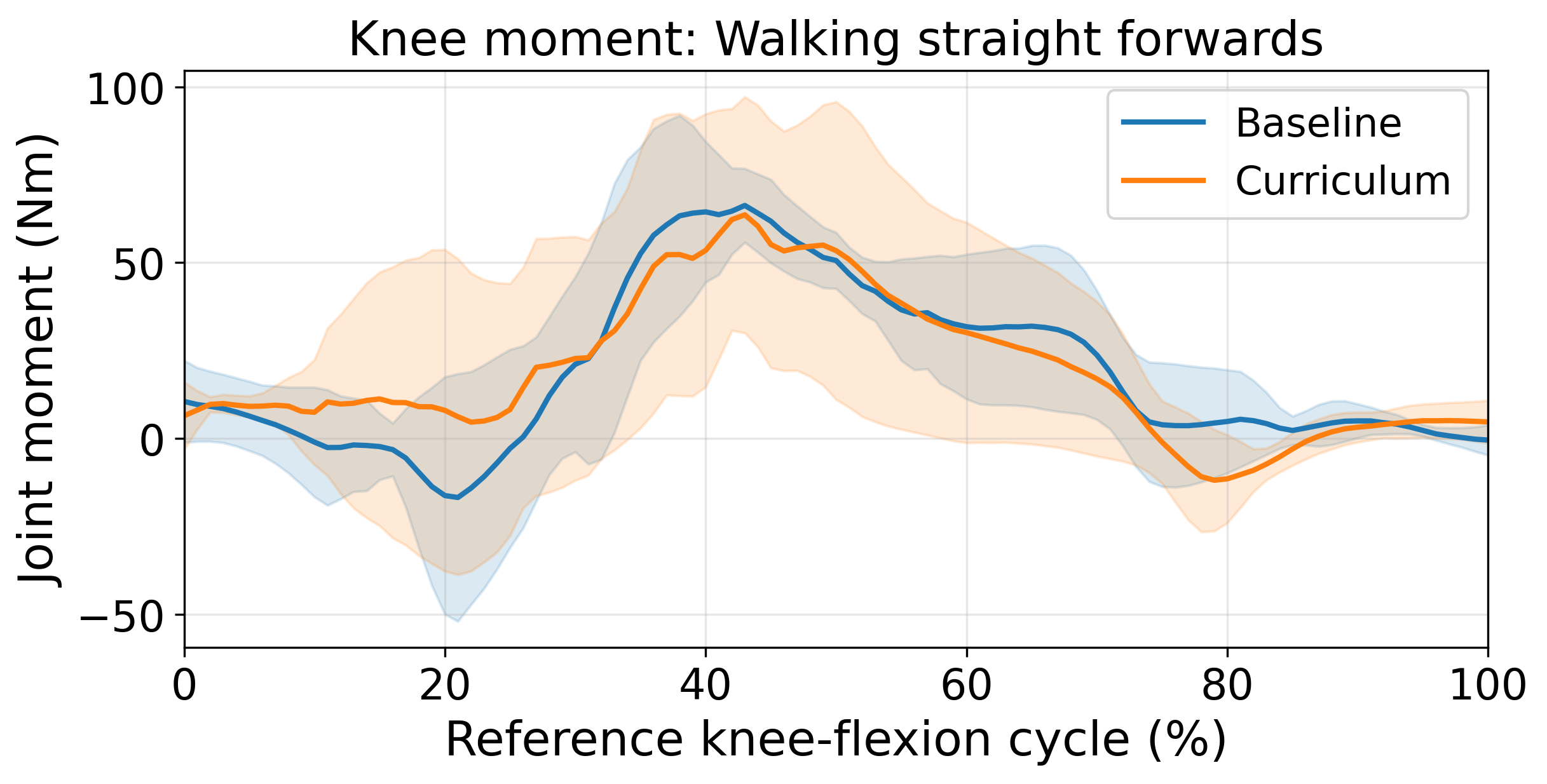}
    \caption{Knee moments of the rectus femoris and semimembranosus of the curriculum controller and the baseline~controller during the walking straight forwards motion. The results are averaged over three reference trajectories from the same subject.}
    \label{fig:knee_moments_walking}
\end{figure}

Inspecting the knee muscle forces in Fig.~\ref{fig:knee_muscle_forces_walking} and the knee moments in Fig.~\ref{fig:knee_moments_walking} during straightforward walking shows that in general, both controllers have similar magnitudes for the rectus femoris and semimembranosus muscles.
% The muscle forces are relatively smooth, although this is done by the simulator, as shown in Eq.~\ref{eq:tau}. 
% The moments are much noisier, which may be due to the accumulation of noise from muscle forces working on the knee.
Similar to the two inspected muscles on each leg, the respective knee moments are roughly equal. Inspecting the same muscle forces and moments for the harder motions shows comparable results.

\subsection{Discussion}
We studied the effect of a curriculum using biased sampling by comparing it to a baseline with uniform sampling. When comparing them based on learning performance, we see that neither reaches a success rate near 100\%. Still, the curriculum is beneficial for success rate, as it reaches 84.6\% success rate on the testing dataset, compared to the 76.0\% success rate of the baseline. Both perform worse on the testing dataset than on the training dataset, which could indicate overfitting. Although over all trajectories the curriculum has better mean tracking error, this seems to hold mainly for the harder motions. For the easier straightforward walking motions, the tracking errors are smaller for the baseline. This indicates that there is a slight tradeoff between successfully completing more motions and lower tracking errors on the motions that are successfully completed. The muscle forces and moments inspected show that there are only minor differences between the two types of controllers in that respect.

% \subsection{Activation in observation}

\section{Conclusion}
To address the issue of training a reinforcement learning tracking controller to track multiple motions, we investigated the effect of a curriculum. Unlike other approaches, we did not change the architecture of the reinforcement learning algorithm and instead focused on the effect of introducing bias into the underlying trajectory sampling process. This leaves the option to combine this approach with different types of learning architectures. Additionally, we validated our approach against a baseline, where the curriculum showed improvement in tracking the kinematics of more~motions. 
% The returns and success rate are higher for the curriculum for both training and testing data. This aligns with the difference in joint angle errors, the largest factor of the reward function, where the curriculum does much better on average. However, inspecting individual motions reveals that the trajectories where the baseline is successful, it also has slightly lower joint angle errors. 
Although the curriculum improved the success rate and tracking on the more difficult motions, the baseline had slightly better tracking on the easier motions. This shows that the approach used in this work introduces a tradeoff between quantity and quality of motions being tracked. Future work could look into combining this with existing approaches that change the reinforcement learning architecture, as the curriculum could be inserted without changing such architectures. Furthermore, a thorough biomechanical analysis to validate the muscle forces and joint moments could illustrate the practical viability of this approach.

% \subsection{Future Work}
% % If I have any interesting ideas for future work, I will put them here.

% Finally, a more thorough biomechanical analysis would demonstrate the practical viability of our approach. An indication of how the muscle activations and torques evolve over time would indicate whether energy minimization is actually achieved. Moreover, comparing to known muscle activations and torques could solidify our approach as a useful alternative to methods like inverse dynamics.

\appendix\label{sec:app}

% \section{Tracking Site Choice}\label{app:end-effector}
% For our reward function in equations~\ref{eq:reward} and~\ref{eq:site_reward}, we use sites. We use the following 14 joints as tracking sites:
% \begin{itemize}
%     \item Pelvis
%     \item Upper body
%     \item Left shoulder
%     \item Left hand
%     \item Left hip
%     \item Left elbow
%     \item Left knee
%     \item Left foot
%     \item Right shoulder
%     \item Right hand
%     \item Right hip
%     \item Right elbow
%     \item Right knee
%     \item Right foot
% \end{itemize}
% We use the pelvis, because that is one of the most important parts of the model, as it is a close approximation of the center-of-mass. The upper body is chosen to represent a way to show how upright the model is. The hands, feet, elbows and knees are chosen as these joints change most in their absolute position. Both sides of the hip and both shoulders are chosen due to them being important for orientation of the whole body.

\subsection{Hyperparameter Values}\label{app:hyperparameter}

The hyperparameter values used for this work are listed in Table~\ref{app:hyperparameter}. 
The training timesteps determine how many total reinforcement learning steps are taken during training. The steps per environment multiplied by the environments are the number of steps collected before each update. These steps are divided into a number of minibatches, which results in the respective minibatch size. The update epochs indicate how many times we update the parameters with the same gradients resulting from the minibatches.

\begin{table}[h]
\vspace{2.5mm}
\centering
\caption{Hyperparameters resulting from tuning.}
\begin{tabular}{|ll|ll|}
\hline
Parameter & Value & Parameter & Value \\ \hline
Learning rate  & 1e-4 & $w_q$ & 0.6  \\
$\gamma$ & 0.99 & $w_v$  & 0.1  \\
Episode horizon & 300 & $w_s$ & 0.2  \\
Entropy coefficient & 0.0 & $w_{\text{pelvis}}$ & 0.1  \\
Minibatch size & 16384 & $w_{\text{size}}$ & 0.01 \\
Minibatches per update & 32 & $w_{\text{rate}}$ & 0.01 \\
Evaluations & 100 & $k_q$ & 10.0   \\
Update epochs & 1 & $k_v$ & 0.5  \\
Environments & 256 & $k_s$ & 100.0  \\
Steps per environment & 2048 & $k_{\text{pelvis}}$ & 5   \\
Training timesteps & 2e9 & Activation function & silu \\
Hidden layers & \multicolumn{3}{l|}{[2048, 2048, 1024, 1024, 512, 512, 512, 512]}\\
\hline
\end{tabular}
\label{tab:tuning_parameters}
\end{table}

\subsection{Evaluation Metrics}\label{app:evaluation_metrics}
During evaluation after training, we measure the performance of the controllers using several metrics. As we evaluate on each trajectory once, the success rate is defined as the percentage of successfully completed trajectories. For return, we take the average undiscounted normalized return at the end of each trajectory, or up to the timestep where the early termination condition was reached:
\begin{equation}
    \frac{\sum_{i = 1}^{|\mathcal{D}|} \sum_{t = 1}^{T_i} r_{i,t}}{|\mathcal{D}|}.
\end{equation}
Here $\mathcal{D}$ is the training or testing dataset and $T_i$ is the number of timesteps until termination on trajectory $i$. The normalization is based on the mean and variance calculated during training.
The joint angle error and joint velocity error are estimated similarly over all timesteps up to termination:
\begin{equation}
    \sqrt{\frac{1}{|\mathcal{D}|}\sum_{i = 1}^{|\mathcal{D}|} \sum_{t = 1}^{T_i} \sum_{j} \frac{(\hat{q}^j_{i,t}-q^j_{i,t})^2}{T_i}},
\end{equation}
where $j$ indexes the joints from the model with the exception of the pelvis.
The joint resultant moment is defined as the sum of generalized forces resulting from the actuators:
\begin{equation}
    \sum_k \frac{\partial l_k(q)}{q_j} p_k,
\end{equation}
where $l_k(q)$ is the actuator length associated with muscle $k$, $q_j$ is the angle of joint $j$ and $p_k$ is the generalized force of muscle $k$. An actuator is the combined muscle and~tendon.

\section*{Acknowledgement}
We thank Raf van de Plas for his insights for the project direction. We would also like to thank the department Delft Center for Systems and Control and in particular Will van Geest and Wim Wien for helping us and giving us access to their GPU servers to run our code.

\bibliographystyle{IEEEtran}
\bibliography{bibliography}

\end{document}